\documentclass[letterpaper]{article} 
\usepackage{aaai2027}  
\usepackage[hyphens]{url}  
\usepackage{graphicx} 
\usepackage{natbib}  
\usepackage{caption} 
\usepackage{algorithm}
\usepackage{algorithmic}

\usepackage{newfloat}
\usepackage{listings}
\DeclareCaptionStyle{ruled}{labelfont=normalfont,labelsep=colon,strut=off} 
\floatstyle{ruled}
\newfloat{listing}{tb}{lst}{}
\floatname{listing}{Listing}

\usepackage{booktabs}
\usepackage{multirow}
\usepackage{amsmath}
\usepackage{amssymb}
\usepackage{bm}
\usepackage{tikz}
\usetikzlibrary{arrows.meta,positioning,fit,backgrounds,calc}
\definecolor{accent}{HTML}{0D6E8C}
\definecolor{accentlt}{HTML}{6FB3C6}
\definecolor{inkgray}{HTML}{5A6672}
\definecolor{warnred}{HTML}{C2453B}
\definecolor{genorange}{HTML}{E67D21}
\definecolor{bothgrey}{HTML}{DBDEE0}

\title{CLASP: Codebook-Locality-Aware Salience Pruning of Visual Tokens for Medical Vision-Language Models}
\author{
Sijin Zhou\textsuperscript{\rm 1,3},
Wei Feng\textsuperscript{\rm 1,3},
Zhuang Qi\textsuperscript{\rm 4},
Zhonghua Wang\textsuperscript{\rm 2,3},\\
Lie Ju\textsuperscript{\rm 5},
Mehrtash Harandi\textsuperscript{\rm 1},
Zongyuan Ge\textsuperscript{\rm 2,3}\corresponding
}
\affiliations{
\textsuperscript{\rm 1}Department of Electrical and Computer Systems Engineering, Monash University, Australia\\
\textsuperscript{\rm 2}Faculty of Information Technology, Monash University, Australia\\
\textsuperscript{\rm 3}Airdoc-Monash Research, Monash University, Australia\\
\textsuperscript{\rm 4}National University of Singapore, Singapore\\
\textsuperscript{\rm 5}University College London, UK\\
sjzhou1995@gmail.com
}

\begin{document}
\maketitle

\begin{abstract}
Medical vision-language models (VLMs) are expensive to deploy because hundreds of visual tokens dominate prefill computation, and pruning those tokens is the most direct remedy. Existing pruners, however, are validated by answer accuracy alone, which in a clinical setting is a weak guarantee: a compressed model can keep answering correctly after the region a clinician would actually read has been discarded. Encoder-side selectors that depend only on a frozen vision encoder are invariant to medical adaptation. When medical and general-domain VLMs share the same encoder, these selectors return identical selections. We propose \textbf{CLASP} (Codebook-Locality-Aware Salience Pruning), a training-free selector that instead reads the multimodal projector, the only visual component that medical training updates. CLASP scores each token by its \emph{readability}, the cosine similarity between its projected embedding and the nearest language-model token embedding, which is low for patches the projector places far from every token the model has, and multiplies it with \textsc{[cls]} attention. Tokens that the frozen encoder over-selects are thus vetoed while a strong saliency ranking is otherwise left intact. Across seven medical VQA benchmarks and three compression ratios, CLASP maintains answer performance on par with the strongest baselines and achieves the highest annotated-region retention among directly comparable baselines on SLAKE at all three budgets, with $5.6$\,ms selection overhead and $44\%$ lower first-token latency.
\end{abstract}

\begin{links}
    \link{Code}{https://github.com/Maplesflower/CLASP-AAAI27}
\end{links}

\section{Introduction}

\begin{figure*}[t]
\centering
\begin{tikzpicture}[
  font=\small,
  img/.style={inner sep=0pt},
  hdr/.style={font=\footnotesize\bfseries,align=center},
  sub/.style={font=\small,align=center,text=black},
  num/.style={font=\small\bfseries,align=center,text=inkgray}]

\node[img] (P1) at (0,0)    {\includegraphics[width=2.75cm]{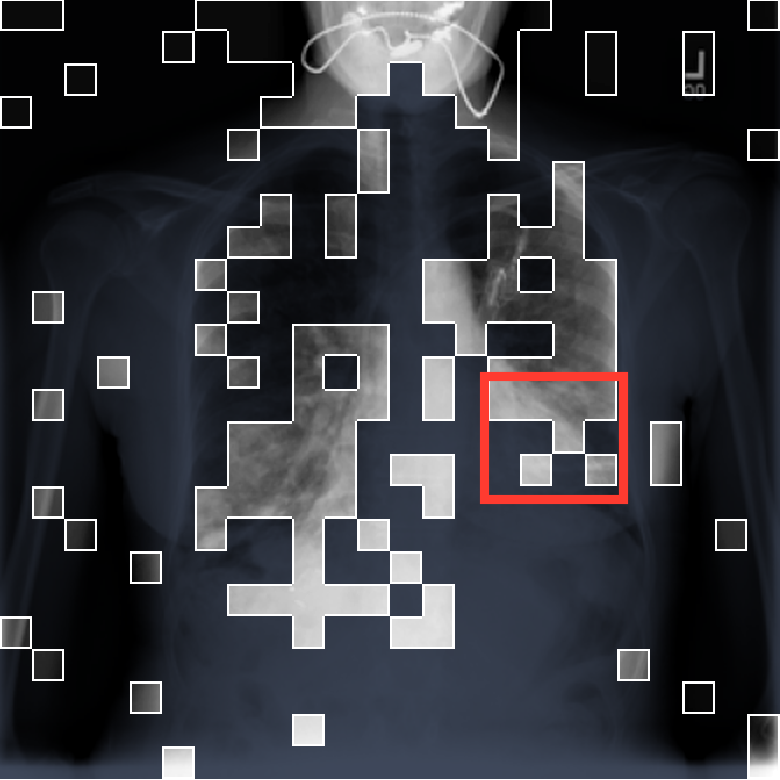}};
\node[img] (P2) at (2.95,0) {\includegraphics[width=2.75cm]{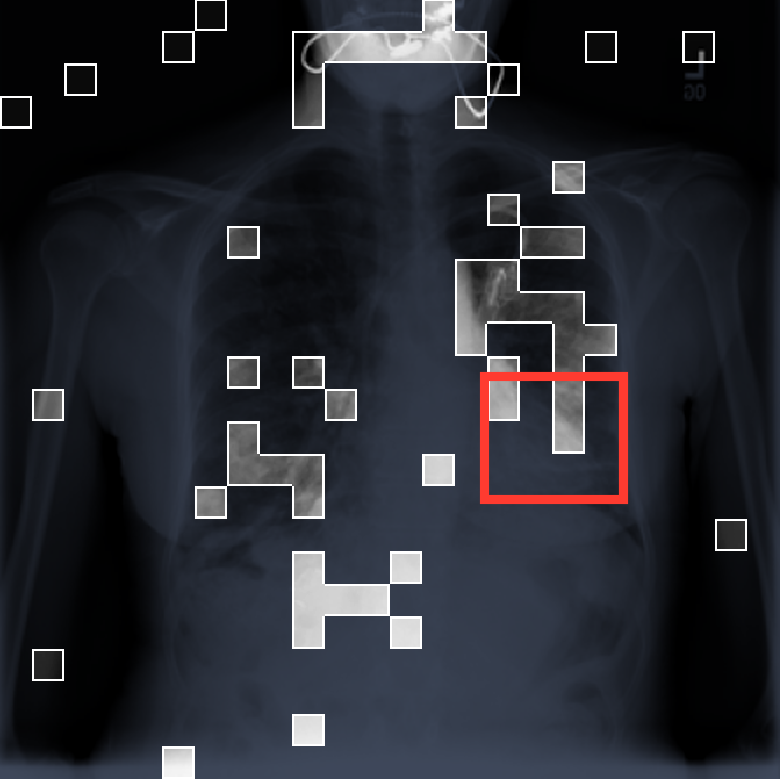}};
\node[img] (P3) at (5.90,0) {\includegraphics[width=2.75cm]{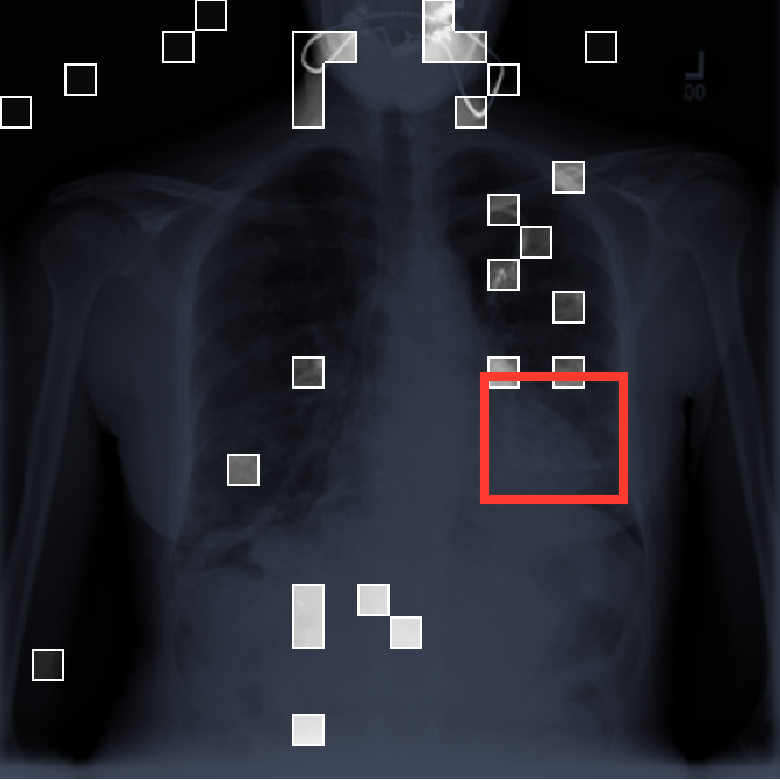}};
\node[hdr,text width=8.8cm] at (2.95,2.35)
  {(a) The tokens that survive \textsc{[cls]}-attention pruning};
\foreach \n/\r in {P1/25, P2/10, P3/5}{\node[sub,below=2pt of \n.south] {$\r\%$ of tokens kept};}

\draw[black!18,line width=0.7pt] (7.85,-2.65) -- (7.85,2.50);

\node[img] (C) at (12.35,-0.55) {\includegraphics[width=6.9cm]{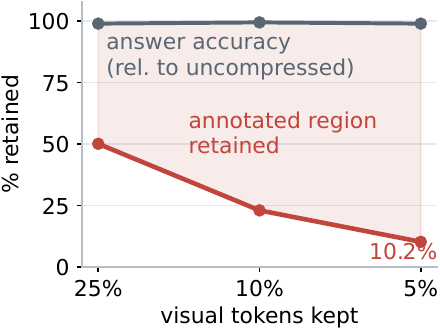}};
\node[hdr,text width=6.8cm] at (12.35,2.35)
  {(b) Answer accuracy does not notice};
\end{tikzpicture}
\caption{Compression that keeps the answer can still throw away the evidence.
(a) The visual tokens a \textsc{[cls]}-attention pruner \citep{zhang2024fastervlm}
forwards for a chest radiograph, with the annotated region boxed in red. (b) Annotated-region retention against closed-ended accuracy on the $580$ annotated
SLAKE images.}
\label{fig:teaser}
\end{figure*}
In vision--language research \citep{li2025promptvad,li2025fine,li2025vtfsl,li2026semmsa}, medical vision-language models (VLMs) such as LLaVA-Med \citep{li2023llavamed} answer free-form
questions about radiology and pathology images. Like their general-domain counterparts they encode
an image into $576$ visual tokens with a CLIP-ViT-L/14 encoder \citep{radford2021clip}, far
outnumbering the textual query and dominating the prefill computation and memory of the language
model. Pruning those tokens is the most direct route to cheaper inference, but a clinical
deployment asks more of a pruner than a benchmark score. Figure~\ref{fig:teaser} shows which tokens
a \textsc{[cls]}-attention pruner \citep{zhang2024fastervlm}, a leading training-free selector,
forwards for a chest radiograph whose annotated region is boxed in red. As the budget tightens the box
empties, the encoder spending what is left on high-contrast anatomy and image borders rather than
on the low-contrast finding. Averaged over the $580$ annotated SLAKE images, the share of the
annotated region reaching the language model falls from $50.1\%$ to $10.2\%$ while closed-ended
accuracy stays at $99$--$100\%$ of the uncompressed model. A compression that keeps the answer
while discarding the evidence is not safe to deploy, and accuracy alone cannot tell the two apart.
Blank-image controls confirm the reading: on SLAKE, the benchmark plotted here, replacing the image
with a blank frame costs $16$ points of closed-ended accuracy, so the line that stays flat under
compression is accuracy the image is producing.

Existing visual-token pruners are not designed for this regime. Methods that spend the budget on
diversity, state of the art on natural images \citep{alvar2025divprune}, dilute a finding that
occupies a single focal region; pruning inside the language model from text-to-image attention
\citep{chen2024fastv,zhang2024sparsevlm} is the least stable option we measure. More
fundamentally, every encoder-side pruner
\citep{zhang2024fastervlm,yang2024visionzip,shang2024prumerge} scores tokens from the vision
encoder's own activations, and a medical VLM inherits that encoder frozen from natural-image CLIP,
so the score is one and the same function for a medical and a general-domain model. We verify this
directly: over $642$ annotated images, \textsc{[cls]} attention ranks the patches of LLaVA-Med and
of the general-domain LLaVA-1.5 \citep{liu2024llava15} identically and selects the same $57$ tokens
on every single image, although the two share no language model and no training data. Whatever
medical adaptation taught the model, these selectors cannot see it.

We seek a selector that is accurate, faithful to the diagnostic region and cheap, while remaining
training-free, acting before the language model and requiring no change to the backbone. Two
questions make this difficult. Where can a signal that responds to medical adaptation come from at
all, if the encoder is frozen? An external prior such as a segmentation mask \citep{ma2024medsam}
is defined outside the model and must be transported into token space through a coarse
patch-to-region alignment, so it is neither guaranteed to agree with what the VLM represents nor
obtainable without running a second model at inference. And \textsc{[cls]} attention is already a
strong selector, so a new signal must act \emph{only where \textsc{[cls]} attention is
insufficient} rather than compete with it: used on its own our projector signal is the weakest
selector we measure (Section~\ref{sec:experiments}), and added on top it introduces a weight that
has to be tuned per dataset and that collapses on SLAKE.

We propose \textbf{CLASP} (Codebook-Locality-Aware Salience Pruning), built directly from
those constraints. \emph{The signal must change when the model is adapted to medicine.} Along the
visual path the encoder is frozen and the language model never sees a patch in isolation, which
leaves the multimodal projector as the only module both updated on medical data and applied to
every token individually. Scoring on the projector's output rather than the encoder's is enough to
break the invariance: where \textsc{[cls]} attention selects identically for a medical and a
general-domain VLM, readability-based selections overlap near chance level. \emph{It must
come from inside the model.} The projector's output already lies in the language model's embedding
space, which lets us compare a projected patch directly against the vocabulary the model writes its
answers in; we define the \emph{readability} of a token as its cosine similarity to the nearest token
embedding. \emph{It
must improve on \textsc{[cls]} attention without putting it at risk.} We therefore normalize both signals per image and take their product, which has no free
parameter and reduces to \textsc{[cls]} attention alone when readability is constant. What it gives up there are tokens the encoder ranks among its most salient but which
the projector maps far from any token embedding; what it gains are less conspicuous regions that do
carry content.

\section{Related Work}\label{sec:related}

\noindent\textbf{Visual token compression for VLMs.}
Visual token compression has become an active route to faster VLM inference, and methods differ
mainly in \emph{where} they act. In-language-model pruners drop image tokens inside the decoder
using text-to-image attention and differ mainly in the schedule: FastV \citep{chen2024fastv}
removes them after one early layer, SparseVLM \citep{zhang2024sparsevlm} adaptively across layers,
and others at several fixed depths \citep{xing2024pyramiddrop}, all at once after a chosen layer
\citep{lin2025vtw}, or on a schedule fitted to the attention statistics \citep{ye2025fitprune}.
That attention concentrates on a few positions is a general property of transformers rather than an
artifact of these methods \citep{xiao2024streamingllm}. Encoder-side methods act before the
language model and tend to yield larger speed-ups, as redundant tokens never enter the decoder:
FasterVLM \citep{zhang2024fastervlm} ranks tokens by CLIP class-token attention, PruMerge
\citep{shang2024prumerge} and VisionZip \citep{yang2024visionzip} keep salient tokens and merge the
rest, as does ToMe \citep{bolya2023tome} for plain ViTs and a line of token reduction inside vision
transformers before it \citep{rao2021dynamicvit,liang2022evit,yin2022avit}; DivPrune
\citep{alvar2025divprune} instead maximizes the diversity of the retained set and HiRED
\citep{arif2025hired} distributes a budget across the tiles of a high-resolution image. LLaVA-Mini
\citep{zhang2025llavamini} retrains the model to work from a single visual token, and compressing
the key-value cache \citep{li2024snapkv} is an orthogonal axis. For encoder-side selectors whose scores depend only on the vision encoder's activations, a frozen
tower makes selection invariant to medical adaptation. Task accuracy remains the primary evaluation
criterion across these approaches.

\begin{figure*}[t]
\centering
\includegraphics[width=\textwidth]{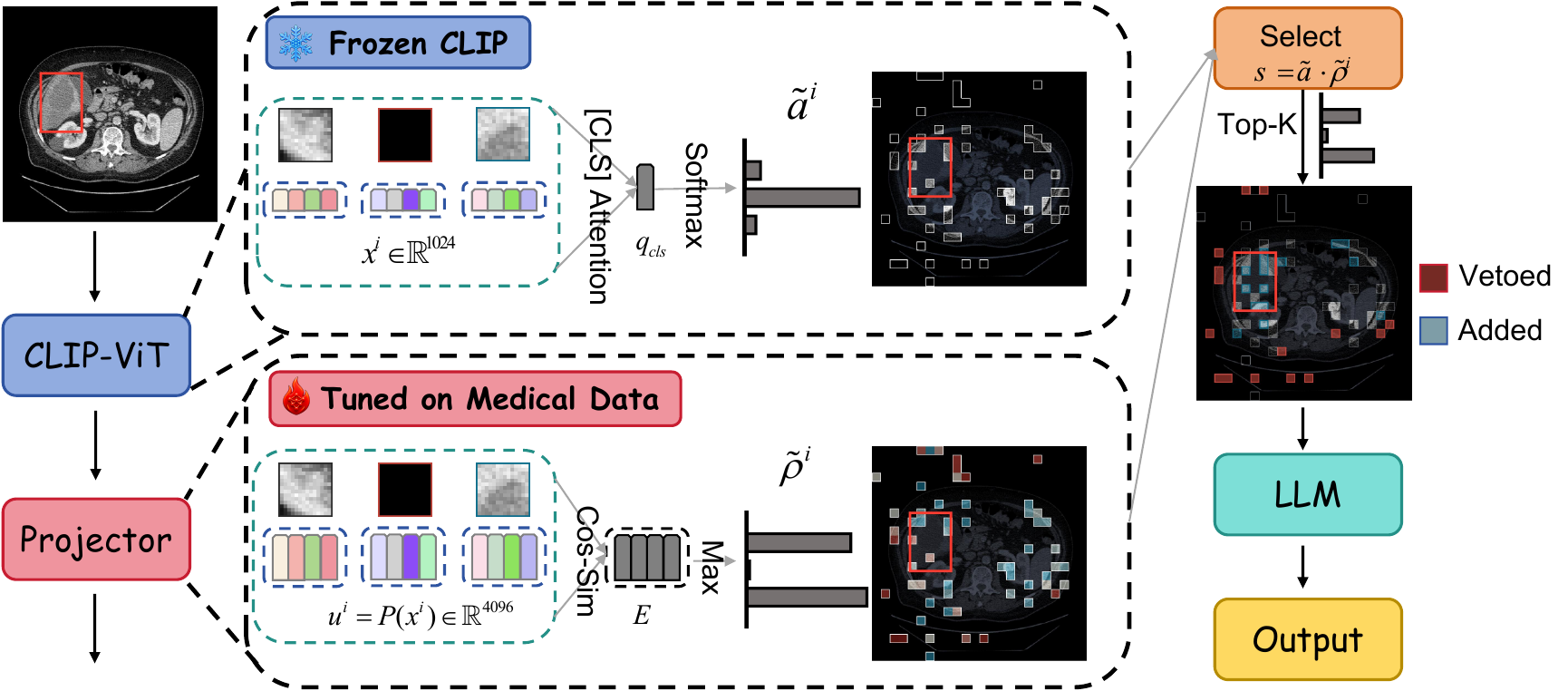}
\caption{CLASP scores every patch twice: with encoder-side saliency fixed under medical adaptation,
and projector-side readability that can respond to it. \textsc{[cls]} attention $a^{i}$ and readability $\rho^{i}$ are
min--max normalized per image and multiplied; a top-$k$ on the product selects the tokens the
language model sees. Red marks what this removes from the \textsc{[cls]} selection, teal what it
adds.}
\label{fig:pipeline}
\end{figure*}

\noindent\textbf{Medical vision-language models.}
Medical VLMs extend the general recipe to clinical images. Because paired biomedical
vision-language data are scarce, the dominant approach freezes a general vision encoder, typically
CLIP-ViT-L/14, and instruction-tunes only the multimodal projector and the language model on
biomedical corpora: LLaVA-Med \citep{li2023llavamed} adapts a LLaVA \citep{liu2023llava} model using
PubMed figure-caption pairs, Quilt-LLaVA \citep{seyfioglu2024quiltllava} builds a histopathology
assistant from educational videos, HuatuoGPT-Vision \citep{chen2024huatuogpt} scales curated
instruction data onto a Qwen2 language model, with related medical VLMs spanning other scales and specialties \citep{moor2023medflamingo,thawakar2024xraygpt,wu2025radfm,zhang2024biomedgpt,tu2023medpalmm}.
For the frozen-encoder models studied here, medical adaptation leaves the vision tower unchanged, making the multimodal projector the only adapted component along the visual pathway. These models are evaluated on medical VQA benchmarks
\citep{lau2018vqarad,liu2021slake,he2020pathvqa}, again by answer accuracy, even though the
clinical question is whether the model attended to the finding.

\noindent\textbf{Token compression for medical models.}
The few compression methods aimed at medical models sit apart from our setting. MedPruner
\citep{liu2026medpruner} is training-free like CLASP but designed for 3D volumetric inputs, a
modality orthogonal to the 2D radiology and pathology VQA we target; a recent whole-slide pathology
method \citep{lyu2025wsivqa} compresses visual and textual features into a trained fixed-length
representation, but requires training and a gigapixel-specific pipeline. We therefore benchmark
against general-purpose pruners re-run in the medical setting, which share CLASP's assumptions, and
position these specialized methods as complementary. Across this literature we are not aware of a
compression study that reports, on medical images, whether the surviving tokens still cover the
expert-annotated regions.

\section{Method}\label{sec:method}
This section builds \textbf{CLASP}, a selector that keeps the visual tokens which are both
salient to the vision encoder and close to the language model's token embeddings
(Figure~\ref{fig:pipeline}). Section~\ref{sec:where} shows
why the first criterion alone cannot adapt to the medical domain, Section~\ref{sec:read} derives the
second from the multimodal projector, and Section~\ref{sec:fusion} combines the two.

\subsection{Preliminaries}\label{sec:prelim}
A medical VLM encodes an image $I$ with a frozen CLIP-ViT-L/14 encoder $f$
\citep{dosovitskiy2021vit,radford2021clip}. Writing
$\bm{Z}\in\mathbb{R}^{(N+1)\times d_v}$ for the token states at the encoder layer whose patch
features the projector reads, the visual input to the rest of the model is
\begin{equation}
\bm{X} = [\bm{x}_{\textsc{cls}};\, \bm{x}^{1},\dots,\bm{x}^{N}] \in \mathbb{R}^{(N+1)\times d_v},
\label{eq:enc}
\end{equation}
a class token together with $N{=}576$ patch tokens of width $d_v$. A multimodal projector
$P:\mathbb{R}^{d_v}\!\to\!\mathbb{R}^{d}$ maps each patch into the language model's embedding space;
we write $\bm{u}^{i}=P(\bm{x}^{i})$ and stack these \emph{visual embeddings} into $\bm{U}$. They are
prepended to the $L$ embeddings of the question and processed by a $T$-layer language model over
$n=N+L$ tokens, whose per-layer prefill cost is quadratic in $n$ through attention and linear
elsewhere \citep{chen2024fastv}. Since $N\!\gg\!L$, both that cost and the KV cache are governed by
the visual tokens.

A pre-LLM pruner exploits this: given a keep ratio $r$ and budget $k=\lfloor rN\rfloor$ it emits a
mask $\bm{m}\in\{0,1\}^{N}$ and forwards only the $k$ selected embeddings, so all $T$ layers run on
$k{+}L$ tokens and both compute and KV cache shrink by $\approx 1-r$ in every layer, against at most
$(1-\ell/T)(1-r)$ for a pruner acting only at decoder layer $\ell$
\citep{chen2024fastv,zhang2024sparsevlm}. What remains is to choose $\bm{m}$ so that the kept
tokens preserve the answer \emph{and} cover the diagnostic region.

\subsection{The Blind Spot of Encoder-Side Selection}\label{sec:where}
Medical instruction tuning updates the projector and language model while leaving the CLIP-ViT-L/14-336 vision tower unchanged \citep{radford2021clip} (Section~\ref{sec:related}). This limits encoder-side access to information.

Let $\varphi[f]$ denote an importance score computed from the internal states of an encoder $f$, so
that $\varphi[f](I)\in\mathbb{R}^{N}$ ranks the patches of image $I$, and write $f_{\text{init}}$ and
$f_{\text{med}}$ for the tower before and after adaptation. Since $f_{\text{med}}\!=\!f_{\text{init}}$, we have
\begin{equation}
\varphi[f_{\text{med}}](I)=\varphi[f_{\text{init}}](I)\quad\text{for all }I.
\label{eq:invariance}
\end{equation}
Any such score is \emph{invariant to medical adaptation}: it returns the same ranking before and
after the model learns any medicine. Medical and general-domain VLMs in this family share the \emph{same} checkpoint, so Eq.~\eqref{eq:invariance} holds across models and training stages (Section~\ref{sec:experiments}).

Every encoder-side pruner is of this form. The dominant signal is [CLS] attention
\citep{zhang2024fastervlm}: across $H$ heads the class token attends over all $N{+}1$ states of
$\bm{Z}$, and writing $\alpha^{(h)}_{i}$ for the weight head $h$ places on patch $i$, the score is
the head average $a^{i}=\frac1H\sum_{h}\alpha^{(h)}_{i}$. VisionZip \citep{yang2024visionzip}, PruMerge
\citep{shang2024prumerge}, ToMe \citep{bolya2023tome} and DivPrune \citep{alvar2025divprune} read
different statistics of $\bm{Z}$, all covered by Eq.~\eqref{eq:invariance}.

This is not a defect of $a^{i}$ as a saliency cue, which is the strongest cue available without
training, but it is blind by construction to what adaptation taught, while what is conspicuous in a
radiograph is bone edges and image borders rather than a small, low-contrast finding. A domain-aware
signal must be read from a representation that medical training touched, which along the visual path leaves only the multimodal projector, whose output is moreover
already expressed in the language model's own basis. We therefore score tokens on $\bm{u}^i$ rather than
$\bm{x}^i$.

\subsection{Readability: Scoring Tokens Against the Vocabulary}\label{sec:read}
We consider three scoring functions of $\bm{u}^i$: its \emph{magnitude}
$\lVert\bm{u}^{i}\rVert$, its \emph{deviation} $\lVert\bm{u}^{i}-\bar{\bm{u}}\rVert$ from the image
mean, and the \emph{readability} defined next. The first two are intra-image, and in medical images
acquisition artifacts, text overlays and field borders depart from the mean at least as much as
findings do.

The vocabulary supplies a reference outside the image, and not an arbitrary one: comparing an
internal state against the token-embedding matrix is the standard way to read what a transformer has
written into its residual stream \citep{geva2022vocab}, and the image side of CLIP has been analyzed
with the same text-anchored decomposition \citep{gandelsman2024clip}. Write
$\bm{E}\in\mathbb{R}^{|\mathcal V|\times d}$ for the \emph{input} token-embedding matrix of the
vocabulary $\mathcal V$, which in Mistral-7B is not tied to the output projection. Its rows are the
points the language model's input distribution is built from, and $P$ is trained so that projected
patches serve as inputs alongside them. Geometrically they form a codebook, though unlike a quantization codebook not one $P$ is
trained to land on. We score a token by its cosine to the nearest codeword:
\begin{equation}
\rho^{i}=\max_{v\in\mathcal V}\cos\!\big(\bm{u}^{i},\bm{E}_v\big)\ \in[-1,1].
\label{eq:rho}
\end{equation}
We call $\rho^{i}$ the \emph{readability} of token $i$, and we are deliberate about what it measures.
It is a distance to the codebook as a whole, not a match to a particular word: which row attains the
maximum carries no information we rely on (Section~\ref{sec:experiments}). A low $\rho^i$ says that
the projected patch has low cosine similarity to all vocabulary embeddings. It does not say the patch contains no pathology, and we make no such claim;
Section~\ref{sec:fusion} therefore uses readability as a veto, not a detector.

Both $\rho^i$ and $\lVert\bm{u}^i\rVert$ fall outside the scope of Eq.~\eqref{eq:invariance}: $\bm{E}$ is shared with the language model, but $P$ is not frozen. Unlike magnitude, $\rho$ depends only on the direction of $\bm{u}^i$, making it comparable across tokens and images.

\subsection{CLASP: Salience Gated by Readability}\label{sec:fusion}
The two signals are complementary and neither suffices alone. Attention $a^i$ says \emph{where} the
frozen encoder looks: spatially coherent and structure-aware, but unchanged by adaptation
(Eq.~\eqref{eq:invariance}). Readability $\rho^i$ says whether a token lands where the language model's
inputs live: sensitive to adaptation, but computed for each token in isolation and therefore carrying no
spatial or contextual information. CLASP keeps the tokens on which the two agree. Since their units and ranges differ, we first normalize each image's signal $g\in\mathbb{R}^{N}$ to $[0,1]$,
\begin{equation}
\tilde g^{\,i}=\begin{cases}
1, & g=\rho,\ \rho\text{ constant},\\
\dfrac{g^{i}-\min_j g^{j}}{\max_j g^{j}-\min_j g^{j}}, & \text{otherwise}.
\end{cases}
\label{eq:minmax}
\end{equation}
apply this to $a$ and $\rho$, and take the product and its top scorers:
\begin{equation}
s^{i}=\tilde a^{\,i}\,\tilde\rho^{\,i},
\qquad
m^{i}=\mathbf{1}\!\left[\,i\in\operatorname*{top\text{-}k}_{j} s^{j}\,\right],\ \ k=\lfloor rN\rfloor.
\label{eq:score}
\end{equation}

Readability has to improve on [CLS] attention without putting it at risk, and the two obvious
alternatives fail that test. Replacing $a$ by $\rho$ discards a ranking that is hard to beat. Adding
them as $\tilde a^{\,i}+\lambda\tilde\rho^{\,i}$ keeps the tokens above a \emph{line} in the unit
square, a half-plane whose tilt is set by a hyperparameter that must be retuned per dataset, and in
which a token extreme in one signal but near zero in the other still survives. The product keeps the
tokens above a \emph{hyperbola}, whose level sets bend away from both axes, so it is the conjunction
of the two signals with no weight to tune. For constant readability, Eq.~\eqref{eq:minmax} sets its gate to one, so
$s^i=\tilde a^{\,i}$ and CLASP preserves the [CLS]-attention ranking of FasterVLM
\citep{zhang2024fastervlm}. Figure~\ref{fig:pipeline} carries three
patches through both signals. The one the product exists to catch is empty background outside the
body that the encoder ranks $4$th of $576$ and whose readability is zero to three decimals; the
product moves it to rank $575$.

Beyond the encoder pass the VLM already performs, CLASP adds the projection of the $N$ patches,
$\mathcal{O}(Nd_vd)$, and one similarity against the vocabulary
$\bm{U}\bm{E}^{\!\top}\!\in\!\mathbb{R}^{N\times|\mathcal V|}$, which costs
$\mathcal{O}(N|\mathcal V|d)$ and dominates the overhead. That similarity is small beside the
prefill the compression removes, but it is not free, and Section~\ref{sec:eff} measures it; the
projection itself is not wasted work, since the embeddings of the kept tokens are reused as the
language model's input. Because $s^i$ depends on the image alone, the mask is computed once per
image and reused for every question about it, at the cost of not being able to use the question to
decide which of several findings matters. CLASP needs no training, no extra parameters and no
annotations, and only a vision tower that exposes [CLS] attention and a projector into the language
model's embedding space; the kept patches retain their spatial order and pass through the language
model unchanged.

\section{Experiments}\label{sec:experiments}

\begin{table*}[t]
\centering
\footnotesize
\setlength{\tabcolsep}{4.2pt}
\begin{tabular}{l ccc c @{\hskip 0.7em} ccccccc c}
\toprule
& \multicolumn{4}{c}{\textbf{Closed-ended accuracy}} & \multicolumn{8}{c}{\textbf{Open-ended recall}}\\
\cmidrule(lr){2-5}\cmidrule(lr){6-13}
Method & RAD & SLAKE & PVQA & Avg\% & RAD & SLAKE & PVQA & C19 & C20 & C21 & KVR & Avg\%\\
\midrule
Uncompressed & 54.6 & 58.3 & 57.2 & 100.0 & 35.4 & 42.5 & 11.5 & 16.2 & 8.5 & 10.8 & 40.1 & 100.0\\
\midrule
\multicolumn{13}{l}{\emph{keep 10\% of the visual tokens}}\\[1pt]
FastV & 52.2 & 56.6 & 57.4 & 97.7 & 32.6 & 40.0 & 9.4 & 15.1 & 4.8 & 9.0 & 27.1 & 81.2\\
SparseVLM & 52.2 & 56.3 & 57.6 & 97.7 & 32.7 & 40.0 & 9.9 & 13.6 & 4.8 & 8.7 & 27.1 & 80.2\\
DivPrune & 52.6 & 53.2 & 58.5 & 96.6 & 35.1 & 41.4 & 10.8 & 14.9 & 7.6 & 11.4 & 39.6 & 96.5\\
MedPruner & 55.4 & 55.8 & 58.9 & 100.0 & 34.2 & 42.4 & 11.2 & 15.3 & 8.9 & 11.7 & 39.7 & 100.1\\
PruMerge & 56.2 & 56.6 & 59.1 & 101.1 & \textbf{36.1} & \textbf{43.8} & 11.1 & \textbf{15.5} & 8.9 & 11.7 & 39.9 & 101.3\\
FasterVLM & 55.8 & 58.0 & 57.6 & 100.8 & 35.1 & 42.8 & 12.9 & 15.3 & 8.9 & \textbf{12.1} & 40.2 & 103.3\\
VisionZip & 55.8 & 58.0 & \textbf{60.2} & 102.3 & 35.7 & 42.2 & 12.0 & 15.4 & 8.4 & 11.6 & 40.0 & 100.7\\
\textbf{CLASP} (ours) & \textbf{56.6} & \textbf{60.3} & 58.7 & \textbf{103.2} & 35.1 & 42.2 & \textbf{13.2} & \textbf{15.5} & \textbf{9.2} & \textbf{12.1} & \textbf{40.3} & \textbf{104.3}\\
\midrule
\multicolumn{13}{l}{\emph{keep 5\% of the visual tokens}}\\[1pt]
FastV & 51.8 & 52.7 & 59.3 & 96.3 & 29.5 & 34.3 & 7.3 & 13.2 & 4.0 & 7.6 & 26.4 & 70.1\\
SparseVLM & 53.0 & 50.1 & 58.7 & 95.2 & 29.2 & 32.3 & 7.4 & 12.5 & 3.8 & 7.6 & 26.4 & 68.7\\
DivPrune & 52.2 & 51.3 & 58.9 & 95.5 & 34.6 & 38.9 & 12.1 & 12.5 & 7.3 & 10.8 & 39.6 & 93.7\\
MedPruner & 53.0 & 44.8 & 58.3 & 91.9 & 33.0 & 38.4 & 11.1 & 12.7 & 6.7 & 10.6 & 39.2 & 90.4\\
PruMerge & 55.8 & 54.4 & 57.4 & 98.6 & 33.4 & 40.9 & 11.1 & 14.8 & 8.6 & 10.7 & 39.7 & 96.9\\
FasterVLM & 55.0 & 57.8 & 57.8 & 100.3 & 35.5 & 42.4 & 12.6 & 15.2 & 7.8 & \textbf{12.1} & 40.2 & 101.0\\
VisionZip & 55.0 & 56.9 & \textbf{60.6} & 101.4 & \textbf{36.5} & 41.5 & 11.3 & \textbf{15.4} & 7.7 & 11.1 & 39.8 & 98.0\\
\textbf{CLASP} (ours) & \textbf{57.0} & \textbf{59.1} & 59.3 & \textbf{103.2} & 35.6 & \textbf{42.5} & \textbf{12.7} & \textbf{15.4} & \textbf{9.2} & 11.6 & \textbf{40.4} & \textbf{103.0}\\
\bottomrule
\end{tabular}
\caption{Per-dataset results on LLaVA-Med v1.5, as absolute scores, with the
uncompressed model in the first row and the mean of the per-dataset ratios to it in the Avg\%
columns. Best per column within each budget in bold.
Protocol in Section~\ref{sec:setup}.}
\label{tab:main}
\end{table*}

\subsection{Experimental Setup}\label{sec:setup}
We prune LLaVA-Med v1.5 \citep{li2023llavamed}, a Mistral-7B \citep{jiang2023mistral} model with a
frozen CLIP-ViT-L/14-336 tower, and Quilt-LLaVA \citep{seyfioglu2024quiltllava}, which places the
same tower behind a Vicuna-7B \citep{zheng2023vicuna}, on VQA-RAD \citep{lau2018vqarad}, SLAKE
\citep{liu2021slake}, PathVQA \citep{he2020pathvqa}, ImageCLEF-VQA-Med 2019, 2020 and 2021
\citep{benabacha2019vqamed,benabacha2020vqamed,benabacha2021vqamed} and Kvasir-VQA
\citep{gautam2024kvasirvqa}, at keep ratios of $25\%$, $10\%$ and $5\%$. The baselines are two
in-language-model pruners, FastV \citep{chen2024fastv} and SparseVLM \citep{zhang2024sparsevlm},
and five that act before it: FasterVLM \citep{zhang2024fastervlm}, VisionZip
\citep{yang2024visionzip}, PruMerge \citep{shang2024prumerge}, DivPrune \citep{alvar2025divprune}
and a 2D MedPruner adaptation \citep{liu2026medpruner}. All pre-LLM baselines forward exactly
$k=\lfloor rN\rfloor$ tokens, so that differences in accuracy reflect which tokens a
selector keeps rather than how many.

Following the LLaVA-Med protocol we score closed-ended questions by exact match and open-ended
answers by token overlap. Per-dataset scores are absolute; Avg\% averages their ratios to the uncompressed model. Closed-ended
accuracy is reported on VQA-RAD, SLAKE and PathVQA, the only three benchmarks carrying enough
yes/no questions for a stable ratio; open-ended answers use all seven.
Accuracy cannot say whether the \emph{evidence} survived compression, so we add a third
measurement: on the $580$ of the $642$ annotated SLAKE images whose boxes cover neither none nor all
of the patch grid, the fraction of the patches
overlapping the union of those boxes that a selector forwards, taken once per image since a pre-LLM
mask does not depend on the question. These boxes label both anatomical structures and pathologies
($44$ labels, of which \emph{Liver} and \emph{Brain Edema} are the most frequent) and we take their
union, so the quantity is retention of the annotated regions rather than of pathology alone. FastV and SparseVLM have no pre-LLM mask, and
VisionZip and PruMerge merge the tokens they drop back into the retained ones, so neither pair can be measured here. For MedPruner, we separately report anchor coverage: the fraction of annotated patches chosen as merging anchors.

\subsection{Main Results}\label{sec:results}
CLASP maintains open-ended recall and closed-ended accuracy on par with the strongest baselines
(Table~\ref{tab:main}). Its open-ended scores exceed those
of FastV and SparseVLM on all $21$ dataset-ratio combinations, DivPrune on $20$, and FasterVLM on
$14$. Its average relative closed-ended score is $102.6$, compared with $102.3$ for VisionZip.
VisionZip exceeds CLASP in five of the nine closed-ended dataset-budget cells and leads all
methods in four. Token recall rewards long answers, so we also report F1. CLASP reaches $99.5\%$
of the uncompressed model's F1, and this metric makes two things visible that recall hides: no method exceeds the
uncompressed model when evaluated using F1, and FastV and SparseVLM have the \emph{highest}
precision of any method, so their failure is truncation rather than wrong answers.
\begin{table}[t]
\centering
\footnotesize
\setlength{\tabcolsep}{1.15pt}
\begin{tabular}{l ccccccc c}
\toprule
Method & RAD & SLAKE & PVQA & C19 & C20 & C21 & KVR & Avg\%\\
\midrule
Uncompressed & 30.0 & 32.8 & 13.4 & 14.7 & 7.1 & 9.9 & 38.1 & 100.0\\
\midrule
\multicolumn{9}{l}{\emph{keep 10\%}}\\[1pt]
DivPrune & 26.2 & 29.1 & 12.3 & 14.0 & 5.8 & 10.1 & 38.0 & 92.4\\
MedPruner & 27.6 & 30.9 & 13.3 & 14.6 & 6.7 & 10.2 & 38.6 & 97.4\\
PruMerge & \textbf{30.0} & 28.6 & 13.3 & \textbf{16.1} & \textbf{7.1} & 10.2 & \textbf{39.0} & \textbf{100.1}\\
FasterVLM & 25.4 & 30.7 & 13.7 & 14.7 & 6.1 & 10.1 & 38.9 & 95.7\\
VisionZip & 27.6 & 28.7 & 13.2 & 13.0 & 6.4 & 10.2 & 38.4 & 94.3\\
\textbf{CLASP} (ours) & 26.2 & \textbf{31.6} & \textbf{15.4} & 15.7 & 6.3 & \textbf{10.4} & 37.4 & 99.5\\
\midrule
\multicolumn{9}{l}{\emph{keep 5\%}}\\[1pt]
DivPrune & 26.0 & \textbf{30.3} & 12.5 & 13.1 & 6.0 & 9.9 & 37.5 & 91.9\\
MedPruner & 26.5 & 24.8 & 12.3 & 13.9 & 5.4 & 9.6 & 37.9 & 89.0\\
PruMerge & 27.9 & 28.9 & 12.1 & 13.5 & \textbf{6.7} & \textbf{10.6} & \textbf{38.5} & 95.0\\
FasterVLM & 24.9 & 29.4 & 13.7 & 13.4 & 6.5 & 9.7 & 36.9 & 93.1\\
VisionZip & 25.2 & 29.0 & 12.4 & \textbf{15.0} & 6.4 & 9.8 & 37.2 & 93.4\\
\textbf{CLASP} (ours) & \textbf{29.4} & 28.4 & \textbf{13.8} & 14.6 & 6.1 & 10.2 & 37.2 & \textbf{96.3}\\
\bottomrule
\end{tabular}
\caption{Open-ended recall on Quilt-LLaVA, a Vicuna-7B histopathology model behind the
same frozen CLIP-ViT-L/14-336 tower. Best per column within each budget in bold.}
\label{tab:quilt}
\end{table}

Pruning inside the language model fails on one axis only. On closed-ended questions, where the
answer is a single word, FastV and SparseVLM lose two or three points, which is how this family is
usually reported. On open-ended answers they lose more than
twenty, and at a $5\%$ budget retain $70.1$ and $68.7$. Discarding tokens after the first decoder
layers leaves enough evidence to choose between \emph{yes} and \emph{no} but not enough to compose
an answer.

Table~\ref{tab:quilt} repeats the comparison on Quilt-LLaVA, a Vicuna-7B histopathology
model behind the same frozen vision tower, on subsets of its own, so absolute values are not
comparable across the two backbones. CLASP retains $99.0\%$ of the uncompressed model's open-ended recall, compared with $97.7\%$
for PruMerge and $96.4\%$ for \textsc{[cls]} attention. The average gain
comes from the $25\%$ and $5\%$ budgets; PruMerge is ahead at a $10\%$ budget.
Closed-ended accuracy is omitted for this backbone because the model rarely emits a bare yes or no:
its uncompressed exact-match score is below the chance floor on three of the five benchmarks
carrying such questions, at $23.9$, $14.3$ and $6.3$, and ratios to those baselines are not
interpretable. Quilt-LLaVA runs exclude FastV/SparseVLM.

\begin{figure}[t]
\centering
\includegraphics[width=\columnwidth]{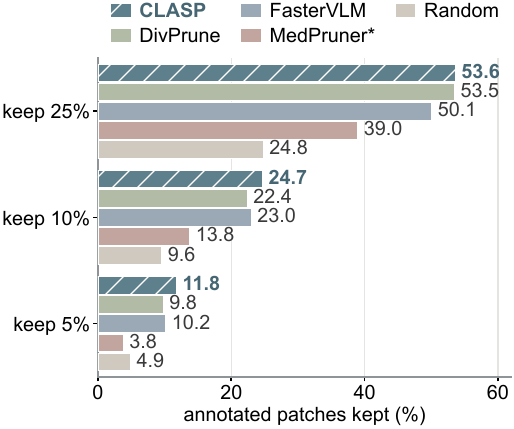}
\caption{Compression discards the evidence long before it costs accuracy. MedPruner* reports anchor coverage rather than direct patch retention.}
\label{fig:retention}
\end{figure}

On the diagnostic-region axis CLASP forwards the most of the annotated regions at every budget
(Figure~\ref{fig:retention}, where random selection fixes the chance level by retaining exactly
its budget), and intersection over union ranks the selectors identically. The margin over FasterVLM is $3.5$ points
at a quarter of the tokens and $1.6$ at a twentieth, the latter a relative gain of $16\%$ on a much
smaller quantity, and it is not concentrated in any one region size: split into quartiles by the area
of the annotated region, CLASP improves on FasterVLM in all twelve cells, by between $0.5$ and $4.2$ points.
Two comparisons are worth recording. DivPrune, the weakest encoder-side pruner on accuracy, is
competitive here, as a diversity objective should be when the criterion rewards spatial coverage.
MedPruner has lower anchor coverage than random selection at the tightest budget. Putting the two axes together, the dissociation this paper is about is visible in
how the selectors move as the budget tightens from $25\%$ to $5\%$: the open-ended recall of CLASP
and FasterVLM spans only $1.3$ and $2.3$ points across the three budgets, while their retained annotated region falls by $42$ and $40$.
DivPrune loses both, and MedPruner loses answer recall and anchor coverage.

\subsection{Efficiency Analysis}\label{sec:eff}
Table~\ref{tab:efficiency} reports $10\%$-budget costs and actual token counts. On one NVIDIA
RTX 4090 (batch size one), TTFT and throughput are medians over $40$ VQA-RAD questions after
six warm-up calls. Compression reduces LLM prefill plus token-selection FLOPs to $15\%$ and the key-value cache to
$13\%$ of the uncompressed baseline: $9.9$\,MB versus $74.8$\,MB ($13.9$\,MB for FastV).
Median time to first token falls from $96.2$ to $53.9$\,ms. Decoding improves from $31.9$ to
$32.5$ tokens/s because the decoder attends over a shorter cache. In contrast, the two
in-language-model pruners decode more slowly than the uncompressed model because their early
layers retain the full sequence. Latency falls less than FLOPs because the vision tower remains
unchanged and other overheads do not scale with sequence length. The vision tower alone takes
$11.0$\,ms. At a $10\%$ budget, LLM prefill alone uses $13\%$ of the original FLOPs, whereas
time to first token remains $56\%$, indicating that sequence-length-independent costs dominate
the remaining latency.

CLASP's vocabulary comparison costs $175$\,GFLOPs, versus $0.3$\,GFLOPs for the other selectors'
similarity computations ($0.02\%$ of prefill). FasterVLM, which omits readability, takes
$48.3$\,ms. The cached normalized vocabulary raises peak memory from $14.9$ to $15.9$\,GB.
Nevertheless, CLASP's selection cost is only $2.4\%$ of the $7.2$ TFLOPs saved by compression.
Half precision accelerates the current fp32 selection step by $3.1\times$; vocabulary subsampling
also reduces this cost with little change in accuracy (Table~\ref{tab:ablation}).

\begin{table}[t]
\centering\small
\setlength{\tabcolsep}{4pt}

\begin{tabular}{@{}l r r r r r@{}}
\toprule
& \# Vis. & FLOPs & TTFT & Decode & Open\\
Method & tok. & (T) & (ms) & (tok/s) & Avg\%\\
\midrule
Uncompressed & 576 & 8.53 & 96.2 & 31.9 & 100.0\\
\midrule
\multicolumn{6}{@{}l}{\emph{pruning inside the language model}}\\
FastV & 576 & 1.57 & 50.9 & 29.5 & 81.2\\
SparseVLM & 576 & --- & 52.0 & 30.0 & 80.2\\
\addlinespace[2pt]
\multicolumn{6}{@{}l}{\emph{pruning before the language model}}\\
FasterVLM & 57 & 1.11 & 48.3 & 32.1 & 103.3\\
MedPruner & 57 & 1.11 & 56.4 & 32.0 & 100.1\\
PruMerge & 57 & 1.11 & 57.5 & 32.4 & 101.3\\
DivPrune & 57 & 1.11 & 57.7 & 32.0 & 96.5\\
\textbf{CLASP} & 57 & 1.29 & 53.9 & 32.5 & 104.3\\
\bottomrule
\end{tabular}
\caption{Cost at a $10\%$ budget. FLOPs cover the prefill and each selector's own arithmetic.}
\label{tab:efficiency}
\end{table}

\begin{figure}[t]
\centering
\includegraphics[width=\columnwidth]{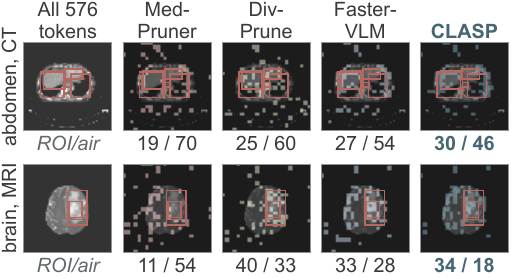}
\caption{Where a fixed budget goes. The $57$ tokens each selector forwards at a $10\%$ budget, with the annotated regions boxed.
Under each panel: the share of the regions that survives and the share of the budget spent on
air. For MedPruner, the displayed positions are merging anchors and the region metric is anchor coverage.}
\label{fig:tokens}
\end{figure}

\subsection{Ablation and Qualitative Analysis}
At a $10\%$ budget, [CLS] attention selects the same $57$ tokens for LLaVA-Med and
LLaVA-1.5 on all $642$ annotated SLAKE images. Readability selections overlap by $9.1\%$
(chance: $57/576=9.9\%$), confirming that only the projector-side signal changes across these models.

To isolate the effect of medical adaptation on selection, we swap only the scoring projector
between aligned pre- and post-adaptation checkpoints, fixing the encoder, vocabulary, token
budget and answering VLM. After selection, both variants use the same final medical projector
and LLM to answer questions. At $10\%$ retention on SLAKE, adaptation raises region coverage from
$23.54\%$ to $24.65\%$, demonstrating improved selection with the answering model unchanged.
Replacing readability with encoder-feature norm yields $24.54\%$ coverage; suppressing background
by image intensity before CLS selection yields $23.94\%$. Their TTFTs are $49.2$ and $49.5$\,ms,
versus $53.9$\,ms for CLASP. CLASP leads these controls in coverage with $4.4$--$4.7$\,ms extra latency.

Table~\ref{tab:ablation} tests the signal and fusion choices. Readability alone reaches $76.7$
relative open-ended recall. This supports using readability to gate a spatial saliency ranking,
rather than asking it alone to decide where to look. Multiplying it with [CLS] attention reaches $103.6$, compared with
$103.4$ for encoder norm. The frozen-encoder control cannot reflect medical adaptation (Eq.~\eqref{eq:invariance}). Readability instead uses the adapted
projector and is invariant to positive rescaling of its output. With CLS attention, projector-magnitude gating and readability restricted to content words of at least three alphabetic characters reach $102.7$ and $102.5$.
The drop under vocabulary restriction indicates that embeddings outside the content-word subset
also contribute to selection, supporting the use of the full vocabulary.
Adding the two signals rather than multiplying them is worse than either the product or
[CLS] attention alone, at $85.0$ and $80.8$ for $\lambda=0.5$ and $1.0$, respectively, because a half-plane keeps
tokens extreme in one signal and near zero in the other. These comparisons support multiplying saliency by full-vocabulary readability.

Figure~\ref{fig:tokens} shows the selection patterns. MedPruner scatters its merging anchors
over the frame, while DivPrune tiles it. [CLS] attention concentrates on high-contrast structure
but also on empty border patches; CLASP keeps those concentrations and gives up the empty ones. A patch is background when its mean intensity is below the image's minimum
patch mean plus $10\%$ of the range between its maximum and minimum patch means.
Using this rule, the share of the $10\%$ budget spent
on background falls from $28.4\%$ for FasterVLM to $23.1\%$ for CLASP. For each modality, we select the image whose CLASP-minus-FasterVLM retention gain is closest to the median.
\begin{table}[t]
\centering\small
\setlength{\tabcolsep}{3.6pt}

\begin{tabular}{@{}cllcc r@{}}
\toprule
\textsc{[cls]} & 2nd signal & Fusion & Closed & Open & $\Delta$\\
\midrule
\checkmark & readability & multiply & \textbf{102.6} & \textbf{103.6} & ---\\
\checkmark & \textbf{encoder} $\lVert\bm{x}\rVert$ & multiply & 101.6 & 103.4 & $-0.2$\\
\checkmark & \textbf{projector} $\lVert\bm{u}\rVert$ & multiply & 101.1 & 102.7 & $-0.9$\\
\checkmark & \textbf{content words} & multiply & 102.5 & 102.5 & $-1.1$\\
\checkmark & \textbf{none} & --- & 100.4 & 102.2 & $-1.4$\\
\checkmark & readability & \textbf{add} & 92.5 & 85.0 & $-18.6$\\
\textbf{--} & readability & --- & 90.8 & 76.7 & $-26.9$\\
\bottomrule
\end{tabular}
\caption{One factor changed at a time, from CLASP. Bold marks the cell that differs from
the first row; $\Delta$ is the change in open-ended recall. Averaged over the three keep ratios, as a percentage of the uncompressed model.}
\label{tab:ablation}
\end{table}

\section{Conclusion}
Visual-token compression for medical vision-language models cannot be validated by answer accuracy
alone. We exhibited a regime in which accuracy is untouched while the annotated region all but
disappears from the input. We also showed that scores computed solely from a frozen encoder are
invariant to medical adaptation, while projector-side scores can respond to it. Multiplying a projector-side signal into \textsc{[cls]} attention costs no parameters, no
training and under six milliseconds, maintains answer performance on par with the strongest
baselines, and achieves the highest annotated-region retention among directly comparable baselines
on SLAKE at every tested budget. Its gain over encoder norm is $0.2$ points in average relative open-ended recall, and we demonstrate
it only on medical VLMs pairing a frozen CLIP tower with a Llama-family language model.

\bibliography{refs}

\clearpage
\appendix
\setcounter{section}{0}
\setcounter{table}{0}
\setcounter{figure}{0}
\renewcommand{\thesection}{\Alph{section}}
\renewcommand{\thetable}{S\arabic{table}}
\renewcommand{\thefigure}{S\arabic{figure}}
\section{Experimental Protocol}
\subsection{Benchmark Composition}
\textbf{Closed-ended questions.} Exact match on yes/no questions is reported on the three benchmarks
that carry enough of them: VQA-RAD ($251$), SLAKE ($355$) and PathVQA ($472$). ImageCLEF-VQA-Med
2019 and 2020 carry $64$ and $32$, and the uncompressed model scores exactly $50.0$ on both;
ImageCLEF-VQA-Med 2021 and Kvasir-VQA carry none. Averaging a $32$-question subset with the others
gives a figure that moves by several points when one question flips, which is why those subsets are
excluded from the closed-ended average rather than reported alongside it.

\smallskip
\noindent\textbf{Open-ended questions.} Token overlap is reported on all seven benchmarks, over
$200$, $706$, $528$, $436$, $468$, $500$ and $2000$ questions respectively for VQA-RAD, SLAKE,
PathVQA, ImageCLEF-VQA-Med 2019, 2020 and 2021, and Kvasir-VQA. VQA-RAD and SLAKE are complete test
sets. The other five are random subsets of the sizes given, drawn once with a fixed seed and reused
for every method and every keep ratio, using identical question sets.

\smallskip
\noindent\textbf{Quilt-LLaVA.} The subsets differ for the second backbone: SLAKE, PathVQA and
Kvasir-VQA are sampled to $500$ questions each. Absolute scores are therefore not comparable across
the two backbones, and only the ratios to each backbone's own uncompressed model are.

\smallskip
\noindent\textbf{Diagnostic-region retention.} The $580$ images are every SLAKE image carrying a
\texttt{detection.json} annotation for which the union of the boxes covers neither none nor all of
the $24\times24$ patch grid. Retention is measured once per image against that union, not once per
question: a pre-LLM mask depends on the image alone, and weighting by question count would overrepresent images with many questions.

\subsection{Per-Baseline Budget Deviations}
Section 4.1 of the paper states that every pre-LLM baseline forwards exactly $k=\lfloor rN\rfloor$
tokens, so that differences in accuracy reflect \emph{which} tokens a selector keeps rather than how
many. Enforcing one budget across methods that natively choose their own requires the departures
from the published methods listed below. Every one of them is a departure in the direction of
comparability, and each is applied identically at all three keep ratios.

\begin{itemize}\itemsep2pt
\item \textbf{FasterVLM}, \textbf{DivPrune} and \textbf{CLASP} select exactly $k$ tokens by
construction, and are run unmodified.
\item \textbf{PruMerge} natively sets its own token count from the interquartile range of the
class-token attention, so the count varies per image. We take the top $k$ patches by that attention
as anchors and merge every non-anchor into its most similar anchor, which is the fixed-budget
variant of the method and always emits exactly $k$ tokens.
\item \textbf{VisionZip} retains $k-8$ dominant patches and merges the remaining patches into
$8$ contextual tokens in the answer-quality experiments, giving exactly $k$ output tokens.
Merged tokens combine multiple patch locations, so their coverage is not directly comparable
with a retained-patch mask. The separate timing run used $k$ dominant tokens without contextual
packing; it is excluded from the efficiency table because its configuration differs from the
answer-quality experiments.
\item \textbf{MedPruner} is published for 3D volumetric inputs. We reimplement its density-informed
nucleus selection for the 2D patch grid: tokens are ranked by centrality in the patch-similarity
graph, the top $k$ are kept, and the remainder are merged into them. Results reported for MedPruner
are therefore results for this 2D reimplementation, not for the published 3D method. Its anchor coverage is the fraction of annotated patches selected as merging anchors; it excludes other patches contributing to merged tokens.
\item \textbf{FastV} and \textbf{SparseVLM} prune inside the language model, after layer $K{=}2$ in
both cases. All $576$ visual tokens pass through the first two decoder layers regardless of $r$, so
their token count reaches $k$ only from layer $2$ onwards. This is why their entry in the efficiency
table of the paper reports $576$ forwarded visual tokens.
\end{itemize}

\subsection{Implementation and Environment}
\noindent\textbf{Software and hardware.} All experiments use PyTorch $2.4.0$ with CUDA $12.1$,
Transformers $4.36.2$, and Python $3.10.20$ on Linux $5.15$, on a single NVIDIA RTX 4090 with
$24$\,GB. Model weights, the vision tower and the projector use fp16; readability is computed in fp32. Greedy decoding uses batch size one and a $64$-token cap.

\smallskip
\noindent\textbf{FLOPs.} Prefill FLOPs follow the per-layer form of Chen et al. (2024),
corrected for grouped-query attention ($8$ key/value heads) and for the gated MLP of Mistral-7B, and
are reported for the sequence the language model actually receives. The figure in Table 3 of the
paper adds each selector's own arithmetic to that prefill, which is why the pre-LLM rows are not
identical despite forwarding the same number of tokens.

\smallskip
\noindent\textbf{Timing protocol.} Time to first token and decoding throughput are medians over
$40$ VQA-RAD questions after six warm-up calls, with the configurations interleaved sample by sample
so that drift in the load of the shared machine falls on all of them equally; throughput is measured
over $32$ forced tokens. Each pruner is removed with its own uninstall hook between configurations,
and every uncompressed measurement is guarded by an assertion that the vision tower still returns
$576$ patches.

\smallskip
\noindent\textbf{Randomness.} The method is deterministic given the image. The random-selection
reference and the fixed benchmark subsets are drawn once with seed $0$ and reused for every method
and every keep ratio, so all comparisons are on identical question sets and identical random masks.

\smallskip
\noindent\textbf{Hyper-parameters.} CLASP has none: the two signals are min--max normalized per
image and multiplied, and $k=\lfloor rN\rfloor$ is set by the budget rather than tuned. The
baselines are run at their published defaults, listed in full below.

\begin{table}[t]
\centering\small
\setlength{\tabcolsep}{5pt}

\begin{tabular}{@{}l l@{}}
\toprule
Method & Setting\\
\midrule
FastV & prune after decoder layer $K=2$, keep $r$\\
SparseVLM & prune from decoder layer $K=2$, keep $r$\\
DivPrune & diversity weight $\lambda=0.5$, keep $r$\\
MedPruner & centrality on the patch-similarity graph, keep $r$\\
PruMerge & top-$r$ \textsc{[cls]} anchors, non-anchors merged\\
VisionZip & $k-8$ dominant + $8$ contextual, $k=\lfloor rN\rfloor$\\
FasterVLM & top-$r$ by \textsc{[cls]} attention\\
\textbf{CLASP} & $s^{i}=\tilde a^{\,i}\tilde\rho^{\,i}$, top-$k$, $k=\lfloor rN\rfloor$\\
\bottomrule
\end{tabular}
\caption{Final settings for every method. $r$ is the keep ratio of the experiment.}
\label{tab:s-hyper}
\end{table}

\section{Blind Controls}
Section 1 of the paper observes that closed-ended accuracy barely moves as the budget tightens while
the annotated region collapses. That observation is only about compression if the accuracy depended
on the image to begin with, so we measure how much of it survives when the image carries no
information at all. Two arms: \emph{blank} replaces the image with a uniform grey frame, which
leaves the architecture and the prompt untouched and removes only the image content; \emph{text
only} drops the image token and passes no image, which is the stricter ablation but also changes the
prompt the model was tuned on, and we therefore read \emph{blank} as the primary control.

\begin{table}[t]
\centering\small
\setlength{\tabcolsep}{4pt}

\begin{tabular}{@{}l l cc cc@{}}
\toprule
& & \multicolumn{2}{c}{Closed-ended} & \multicolumn{2}{c}{Open-ended}\\
\cmidrule(lr){3-4}\cmidrule(lr){5-6}
Benchmark & Input & Score & \% & Score & \%\\
\midrule
\multirow{3}{*}{SLAKE} & uncompressed & 58.3 & 100.0 & 42.5 & 100.0\\
 & blank frame & 42.0 & \textbf{72.0} & 23.7 & \textbf{55.7}\\
 & text only & 43.4 & 74.4 & 22.2 & 52.3\\
\midrule
\multirow{3}{*}{VQA-RAD} & uncompressed & 54.6 & 100.0 & 35.4 & 100.0\\
 & blank frame & 53.0 & 97.1 & 30.0 & 84.7\\
 & text only & 45.8 & 83.9 & 29.0 & 82.0\\
\midrule
\multirow{3}{*}{PathVQA} & uncompressed & 57.2 & 100.0 & 11.5 & 100.0\\
 & blank frame & 57.8 & 101.1 & 7.7 & 67.6\\
 & text only & 59.5 & 104.1 & 9.8 & 85.7\\
\bottomrule
\end{tabular}
\caption{What survives with no image information, on the three benchmarks carrying
closed-ended questions, as absolute scores and as a percentage of the uncompressed model.}
\label{tab:s-blind}
\end{table}

Table~\ref{tab:s-blind} separates the three benchmarks sharply. On SLAKE the image is load-bearing:
a blank frame costs $16.3$ points of closed-ended accuracy, taking the model below the $50$-point
chance floor for yes/no questions, and it costs $44\%$ of open-ended recall. Figure 1(b) of the
paper is measured on SLAKE, so the accuracy that stays flat there as the budget tightens is accuracy
the image is demonstrably producing.

On the other two the closed-ended metric is close to image independent. VQA-RAD keeps $97.1\%$ of
its closed-ended score with a blank frame, and PathVQA keeps $101.1\%$, that is, it scores higher
without the image than with it. This is worth stating plainly because it cuts against the
convenience of our own tables: closed-ended exact match is a weak instrument on two of the three
benchmarks that carry it, and the reader should weight the SLAKE column accordingly. It is also the
paper's own thesis arriving from a second direction. A metric maintained with a grey rectangle cannot establish that the compressed model still uses visual information.

Open-ended recall behaves differently. Every benchmark loses between $15$ and $44$ points of it when
the image is removed, so the axis on which the paper's main comparison is made does depend on the
image throughout.

\section{The Milder Budgets}
Tables 1 and 2 of the paper report the $10\%$ and $5\%$ budgets, where the selectors separate. We
also ran $25\%$ and $50\%$ on the full protocol and give them here.
Table~\ref{tab:s-milder} shows why neither is in the paper: as the budget loosens the selectors
converge on the uncompressed model, the spread among the six pre-LLM methods falls below the spread
across benchmarks, and the ordering stops carrying information about selection quality. At $50\%$
CLASP is not first, MedPruner and VisionZip being ahead of it on open-ended recall and VisionZip on
closed-ended accuracy. The two in-language-model pruners are the exception, already losing thirteen
points of open-ended recall with half the tokens still present.

\begin{table*}[t]
\centering
\footnotesize
\setlength{\tabcolsep}{4.2pt}
\begin{tabular}{l ccc c @{\hskip 0.7em} ccccccc c}
\toprule
& \multicolumn{4}{c}{\textbf{Closed-ended accuracy}} & \multicolumn{8}{c}{\textbf{Open-ended recall}}\\
\cmidrule(lr){2-5}\cmidrule(lr){6-13}
Method & RAD & SLAKE & PVQA & Avg\% & RAD & SLAKE & PVQA & C19 & C20 & C21 & KVR & Avg\%\\
\midrule
Uncompressed & 54.6 & 58.3 & 57.2 & 100.0 & 35.4 & 42.5 & 11.5 & 16.2 & 8.5 & 10.8 & 40.1 & 100.0\\
\midrule
\multicolumn{13}{l}{\emph{keep 25\% of the visual tokens}}\\[1pt]
FastV & 55.0 & 57.8 & 57.8 & 100.3 & 34.2 & 40.3 & 10.0 & 16.1 & 6.0 & 9.1 & 27.8 & 85.9\\
SparseVLM & 54.6 & 56.9 & 57.6 & 99.4 & 34.3 & 40.0 & 9.5 & 16.0 & 6.1 & 8.8 & 27.9 & 85.0\\
DivPrune & 53.0 & 55.8 & 58.3 & 98.2 & 36.3 & 42.0 & 10.9 & 16.2 & 8.3 & 11.3 & 40.0 & 99.7\\
MedPruner & 55.8 & 56.3 & 58.9 & 100.6 & 35.7 & 41.4 & \textbf{12.2} & 16.1 & 8.8 & 11.0 & 40.2 & 101.3\\
PruMerge & \textbf{56.6} & 58.0 & 58.0 & 101.6 & 34.5 & \textbf{42.0} & 11.8 & 15.8 & 8.9 & 11.6 & \textbf{40.3} & 101.3\\
FasterVLM & 54.6 & 57.8 & 57.8 & 100.1 & 35.1 & 41.9 & 11.9 & \textbf{16.6} & 9.1 & 11.5 & 40.1 & 102.3\\
VisionZip & 56.2 & \textbf{58.3} & \textbf{61.2} & \textbf{103.3} & 36.0 & 41.9 & 11.3 & 16.4 & 9.0 & \textbf{11.8} & 40.2 & 102.0\\
\textbf{CLASP} (ours) & 55.8 & 58.0 & 58.7 & 101.4 & \textbf{36.8} & 42.0 & 11.9 & 16.5 & \textbf{9.3} & 11.7 & 40.1 & \textbf{103.5}\\
\midrule
\multicolumn{13}{l}{\emph{keep 50\% of the visual tokens}}\\[1pt]
FastV & \textbf{55.0} & 59.1 & 57.8 & 101.1 & 35.7 & 39.6 & 9.9 & 16.0 & 6.3 & 9.4 & 28.2 & 87.3\\
SparseVLM & \textbf{55.0} & 59.4 & 57.6 & 101.1 & 35.0 & 40.0 & 9.2 & 16.3 & 6.4 & 9.6 & 28.1 & 86.8\\
DivPrune & 54.2 & 58.6 & 58.0 & 100.4 & 35.5 & 41.8 & 11.1 & \textbf{16.5} & 8.2 & \textbf{11.1} & 40.2 & 99.6\\
MedPruner & 54.2 & 59.4 & 58.3 & 101.0 & 35.5 & \textbf{42.5} & \textbf{12.0} & 16.4 & 8.7 & \textbf{11.1} & 40.2 & \textbf{101.6}\\
PruMerge & \textbf{55.0} & \textbf{60.3} & 57.8 & 101.7 & 35.3 & 42.2 & 11.7 & 16.1 & 8.7 & 10.8 & 40.2 & 100.2\\
VisionZip & \textbf{55.0} & 58.9 & \textbf{60.2} & \textbf{102.3} & \textbf{35.9} & 42.3 & 11.8 & 15.8 & \textbf{8.9} & \textbf{11.1} & 40.2 & 101.4\\
FasterVLM & 54.6 & 60.0 & 57.8 & 101.3 & 35.1 & 42.2 & 10.9 & 15.6 & 8.6 & 10.6 & \textbf{40.3} & 98.6\\
\textbf{CLASP} & \textbf{55.0} & 59.7 & 58.7 & 101.9 & 35.4 & 42.4 & 11.0 & 16.0 & 8.3 & 11.0 & 40.1 & 99.1\\
\bottomrule
\end{tabular}
\caption{LLaVA-Med v1.5 at the two milder budgets. Same protocol as Table 1 of the paper;
best per column within each budget in bold.}
\label{tab:s-milder}
\end{table*}

\begin{table}[t]
\centering
\footnotesize
\setlength{\tabcolsep}{1.15pt}
\begin{tabular}{l ccccccc c}
\toprule
Method & RAD & SLAKE & PVQA & C19 & C20 & C21 & KVR & Avg\%\\
\midrule
Uncompressed & 30.0 & 32.8 & 13.4 & 14.7 & 7.1 & 9.9 & 38.1 & 100.0\\
\midrule
DivPrune & \textbf{31.1} & 28.8 & 13.0 & 12.6 & 6.1 & 10.2 & \textbf{38.9} & 94.9\\
MedPruner & 29.2 & 30.3 & \textbf{17.2} & 13.0 & 6.8 & 10.1 & 38.2 & 100.6\\
PruMerge & 27.1 & 29.5 & 14.2 & 15.4 & 6.6 & 10.0 & 38.3 & 97.9\\
FasterVLM & 27.8 & \textbf{30.8} & 16.4 & 13.7 & \textbf{7.4} & 9.7 & 38.1 & 100.4\\
VisionZip & 29.1 & 30.2 & 15.5 & 15.2 & 7.0 & 9.8 & 38.4 & 100.9\\
\textbf{CLASP} (ours) & 26.0 & 30.6 & 16.4 & \textbf{15.8} & 6.8 & \textbf{10.3} & 37.9 & \textbf{101.2}\\
\bottomrule
\end{tabular}
\caption{Quilt-LLaVA at a $25\%$ budget, the block omitted from Table 2 of the paper.
Open-ended recall; column maxima are bold.}
\label{tab:s-r25-quilt}
\end{table}

\section{Retention of the Annotated Regions}
\noindent\textbf{Intersection over union.} Figure 3 of the paper plots recall of the annotated
finding. Table~\ref{tab:s-iou} adds intersection over union between the kept-token mask and the
annotated union. The two rank the selectors identically at all three budgets, which is why only one is
plotted.

\begin{table}[t]
\centering\small
\setlength{\tabcolsep}{3.2pt}

\begin{tabular}{@{}l cc cc cc@{}}
\toprule
& \multicolumn{2}{c}{keep $25\%$} & \multicolumn{2}{c}{keep $10\%$} & \multicolumn{2}{c}{keep $5\%$}\\
\cmidrule(lr){2-3}\cmidrule(lr){4-5}\cmidrule(lr){6-7}
Selector & Rec. & IoU & Rec. & IoU & Rec. & IoU\\
\midrule
Random & 24.8 & 7.3 & 9.6 & 4.6 & 4.9 & 3.0\\
DivPrune & 53.5 & 16.2 & 22.4 & 10.4 & 9.8 & 5.8\\
FasterVLM & 50.1 & 14.8 & 23.0 & 10.9 & 10.2 & 6.4\\
$\tilde a\cdot\lVert\bm{u}\rVert$ & 48.5 & 14.5 & 23.3 & 11.2 & 9.9 & 6.3\\
$\tilde a\cdot\lVert\bm{x}\rVert$ & 52.6 & 15.7 & 24.5 & 11.8 & 11.2 & 7.1\\
\textbf{CLASP} & 53.6 & 16.3 & 24.7 & 12.0 & 11.8 & 7.5\\
\midrule
MedPruner (anchors) & 39.0 & 11.4 & 13.8 & 6.6 & 3.8 & 2.4\\
\bottomrule
\end{tabular}
\caption{Retention of the annotated regions on the $580$ annotated SLAKE images, measured
once per image against the union of all boxes on it. Recall is the share of annotated patches
forwarded; IoU is between the kept-token mask and the annotated union. MedPruner reports anchor coverage and anchor-mask IoU, shown separately below.}
\label{tab:s-iou}
\end{table}

\smallskip
\noindent\textbf{By region size.} Section 4.2 of the paper states that CLASP improves on FasterVLM
in all twelve area-by-budget cells, by between $0.5$ and $4.2$ points. Table~\ref{tab:s-quart} gives
them. The images are split into quartiles by the annotated area as a fraction of the
$24\times24$ patch grid.

\begin{table}[t]
\centering\small
\setlength{\tabcolsep}{2.5pt}

\begin{tabular}{@{}l ccc ccc ccc@{}}
\toprule
& \multicolumn{3}{c}{keep $25\%$} & \multicolumn{3}{c}{keep $10\%$} & \multicolumn{3}{c}{keep $5\%$}\\
\cmidrule(lr){2-4}\cmidrule(lr){5-7}\cmidrule(lr){8-10}
Quartile & F. & C. & $\Delta$ & F. & C. & $\Delta$ & F. & C. & $\Delta$\\
\midrule
Q1 smallest & 55.6 & 58.0 & $+2.4$ & 27.5 & 28.0 & $+0.5$ & 11.2 & 13.1 & $+1.9$\\
Q2 & 54.7 & 58.6 & $+3.8$ & 25.1 & 27.2 & $+2.2$ & 11.5 & 13.0 & $+1.5$\\
Q3 & 47.7 & 51.2 & $+3.5$ & 20.4 & 22.4 & $+2.1$ & 8.8 & 10.4 & $+1.7$\\
Q4 largest & 42.2 & 46.4 & $+4.2$ & 19.1 & 20.9 & $+1.9$ & 9.5 & 10.7 & $+1.2$\\
\bottomrule
\end{tabular}
\caption{Annotated-region retention by region size. Results for FasterVLM and CLASP, with their difference, at each budget on $580$ images.}
\label{tab:s-quart}
\end{table}

\begin{figure}[t]
\centering
\includegraphics[width=\columnwidth]{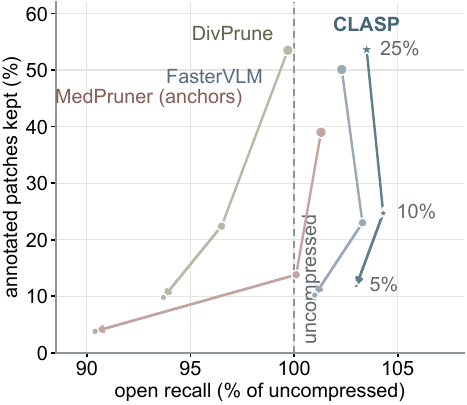}
\caption{Annotated-region retention against open-ended recall for each selector as budgets decrease from $25\%$ to $5\%$. Retention follows Figure 3; recall averages seven benchmarks (Table 1). MedPruner uses anchor coverage.}
\label{fig:s-traj}
\end{figure}

Figure~\ref{fig:s-traj} places each selector on the two axes at once as the budget tightens. For
CLASP and FasterVLM the paths are almost vertical: open-ended recall spans only $1.3$ and $2.3$ points across the three budgets
while the share of the annotated regions they forward falls by $42$ and $40$. This is the
dissociation the paper is about, and CLASP does not remove it; it only shifts the whole path to the
right and upward. DivPrune loses answer recall and region retention together; MedPruner loses answer recall and anchor coverage.

\section{Alternative Metrics}
The paper reports open-ended token recall in its tables and closed-ended accuracy as a macro average
over the three benchmarks with a substantial yes/no subset. Table~\ref{tab:s-metrics} gives the
alternatives for both. On the open-ended side, recall rewards long answers and several pre-LLM
selectors exceed $100$ on it, but none exceeds the uncompressed model when evaluated using F1;
FastV and SparseVLM have the highest precision of any method and the lowest F1, which is the
signature of truncation rather than of wrong answers. On the closed-ended side, \emph{macro-3}
averages the per-dataset ratios over VQA-RAD, SLAKE and PathVQA and reproduces the Avg\% column of
Table 1 of the paper; \emph{macro-5} adds ImageCLEF-VQA-Med 2019 and 2020, whose yes/no subsets hold
$64$ and $32$ questions; \emph{micro} pools all $1174$ questions. CLASP has the highest observed mean under all three conventions, while answer performance
remains on par with the strongest baselines. VisionZip exceeds CLASP in five of the nine
closed-ended dataset-budget cells, leading all methods in four of them.

\begin{table}[t]
\centering\small
\setlength{\tabcolsep}{4.4pt}

\begin{tabular}{@{}l ccc ccc@{}}
\toprule
& \multicolumn{3}{c}{Open-ended} & \multicolumn{3}{c}{Closed-ended}\\
\cmidrule(lr){2-4}\cmidrule(lr){5-7}
Method & Prec. & Rec. & F1 & macro-3 & macro-5 & micro\\
\midrule
FastV & 101.2 & 79.0 & 91.5 & 98.1 & 93.9 & 98.1\\
SparseVLM & 100.8 & 78.0 & 90.9 & 97.4 & 92.8 & 97.2\\
DivPrune & 94.3 & 96.6 & 94.6 & 96.8 & 95.0 & 97.1\\
MedPruner & 96.2 & 97.3 & 96.2 & 97.5 & 94.3 & 97.3\\
PruMerge & 96.6 & 99.8 & 97.1 & 100.4 & 96.1 & 99.6\\
VisionZip & 97.7 & 100.2 & 98.1 & 102.3 & 97.4 & 101.9\\
FasterVLM & 98.0 & 102.2 & 99.0 & 100.4 & 97.3 & 99.9\\
\textbf{CLASP} & 98.2 & 103.6 & 99.5 & 102.6 & 98.4 & 102.0\\
\bottomrule
\end{tabular}
\caption{Open-ended and closed-ended results under alternative metrics and conventions,
averaged over the three keep ratios, as a percentage of the uncompressed model.}
\label{tab:s-metrics}
\end{table}

\section{Full Ablation}
The paper reports five of the eight projector-signal configurations that were run on the complete
seven-benchmark protocol. Table~\ref{tab:s-abl} gives all eight together with the $\tilde a$-only
reference. Two things are visible that the shortened table in the paper cannot show. Every additive
fusion falls far below every multiplicative one, so the failure of the sum is a property of the
half-plane rather than of one mixing weight. And restricting the vocabulary to content words leaves
closed-ended accuracy where CLASP puts it while costing about a point of recall, so the veto is not
carried by any particular class of token.

\begin{table}[t]
\centering\small
\setlength{\tabcolsep}{3.4pt}

\begin{tabular}{@{}l c cccc c@{}}
\toprule
& & \multicolumn{4}{c}{Open recall} & \\
\cmidrule(lr){3-6}
Selection score & Closed & $25\%$ & $10\%$ & $5\%$ & Avg & F1\\
\midrule
$\tilde a$ alone (FasterVLM) & 100.4 & 102.3 & 103.3 & 101.0 & 102.2 & 99.0\\
\textbf{CLASP} $\tilde a\cdot\tilde\rho$ & 102.6 & 103.5 & 104.3 & 103.0 & 103.6 & 99.5\\
$\tilde a\cdot\lVert\bm{x}\rVert$ & 101.6 & 102.7 & 103.3 & 104.3 & 103.4 & 99.3\\
$\tilde a\cdot\lVert\bm{u}\rVert$ & 101.1 & 102.2 & 104.2 & 101.8 & 102.7 & 98.5\\
$\tilde a\cdot\tilde\rho_{\mathrm{cw}}$ & 102.5 & 102.3 & 102.5 & 102.7 & 102.5 & 98.9\\
$\tilde a+0.5\,\tilde\rho$ & 92.5 & 89.0 & 83.5 & 82.5 & 85.0 & 86.4\\
$\tilde a+1.0\,\tilde\rho$ & 91.6 & 84.7 & 79.3 & 78.5 & 80.8 & 83.4\\
$\tilde a+1.0\,\tilde\rho_{\mathrm{cw}}$ & 94.2 & 99.2 & 93.3 & 85.0 & 92.5 & 93.2\\
$\tilde\rho$ alone & 90.8 & 80.0 & 75.9 & 74.3 & 76.7 & 80.0\\
\bottomrule
\end{tabular}
\caption{Every selection score run on the full protocol, as a percentage of the
uncompressed model. Open recall is given per keep ratio and averaged; closed accuracy and F1 are
averages over the three ratios. $\bm{x}$ is the encoder state, $\bm{u}=P(\bm{x})$ the projected
embedding, $\tilde\rho_{\mathrm{cw}}$ readability against content words only.}
\label{tab:s-abl}
\end{table}

\smallskip
\noindent\textbf{An exploratory sweep on one benchmark.} Six further configurations were run on
VQA-RAD alone, at keep ratios of $10\%$ and $5\%$, and were not carried to the other six benchmarks
because none was competitive. As a percentage of the uncompressed model on that benchmark, open
recall at the two ratios was: projected magnitude alone $82.6$ and $83.9$;
$\tilde a\cdot\lVert\bm{u}-\bar{\bm{u}}\rVert$ $99.6$ and $100.8$;
$\tilde a+\lambda\lVert\bm{u}\rVert$ at $\lambda\in\{0.5,1.0,2.0\}$ between $80.4$ and $85.6$; and
$\tilde a+\lVert\bm{u}-\bar{\bm{u}}\rVert$ $93.7$ and $93.9$. For reference CLASP scored $98.9$ and
$100.5$ and \textsc{[cls]} attention alone $99.1$ and $100.2$ on the same questions. The additive
sweep is the informative part: three weights spanning a factor of four all sit about twenty points
below the product, the same collapse the full table shows for $\tilde a+\lambda\tilde\rho$.

\begin{table*}[t]
\centering\small

\begin{tabular}{l cc cc r}
\toprule
& \multicolumn{2}{c}{Region coverage} & \multicolumn{2}{c}{SLAKE answers ($10\%$)} & TTFT\\
Selection score & $10\%$ & $5\%$ & Open & Closed & (ms)\\
\midrule
CLS & 23.03 & 10.22 & 42.79 & 58.03 & 48.3\\
CLS $\times$ encoder norm & 24.54 & 11.24 & 42.93 & 58.59 & 49.2\\
CLS with background suppression & 23.94 & 11.02 & 42.41 & 58.87 & 49.5\\
CLASP, pre-adaptation scorer & 23.54 & 10.67 & 42.06 & 58.59 & 54.2\\
CLASP, adapted scorer & 24.65 & 11.81 & 42.2 & 60.28 & 53.9\\
\midrule
BiomedCLIP saliency & 24.40 & 11.31 & 42.41 & 59.15 & 76.3\\
BiomedCLIP-guided CLASP & 25.92 & 12.94 & 42.95 & 61.13 & 79.8\\
\bottomrule
\end{tabular}
\caption{Controls for the selection signal. Coverage and answer scores are percentages.
Coverage is measured at both budgets; answer scores and TTFT are reported at $10\%$ retention.}
\label{tab:s-controls}
\end{table*}

\section{Controlled Selection Experiments}
\label{sec:control-details}
We test whether medical adaptation improves the selection signal and whether encoder-feature
norm or simple background suppression can provide the same region retention. Coverage uses the
same $580$ eligible annotated SLAKE images and union-of-boxes patch masks as the main evaluation.
The $10\%$ and $5\%$ budgets retain $57$ and $28$ of $576$ patches, respectively. Open and closed
scores in Table~\ref{tab:s-controls} are absolute SLAKE test scores at $10\%$ retention. The
answering VLM and evaluation samples are held fixed across the controls.

\noindent\textbf{Projector adaptation.}
The scoring projectors are aligned checkpoints from the same training chain, before and after
medical adaptation; the pre-adaptation checkpoint is not a random projector. Only the projector
used to compute readability changes. The encoder features, vocabulary embeddings, normalization,
fusion and token budget are fixed. After selection, both variants use the same final medical
projector and LLM to answer questions. Coverage increases from $23.54\%$ to $24.65\%$ at $10\%$
retention and from $10.67\%$ to $11.81\%$ at $5\%$, supporting the contribution of adaptation to
token selection with the answering model unchanged.

\noindent\textbf{Norm and background controls.}
The norm control replaces readability with the encoder-feature norm and retains the normalized
multiplicative fusion with CLS saliency. The background control suppresses patches identified by
the paper's image-intensity rule, then selects the same number of tokens by CLS saliency. The rule
identifies background when a patch mean intensity is less than the image's minimum patch mean
plus $10\%$ of the range between its maximum and minimum patch means.
CLASP has higher coverage at both budgets than these controls. At $5\%$, coverage is $11.81\%$
for CLASP, $11.24\%$ for norm and $11.02\%$ for background suppression. At $10\%$, their TTFTs are
$53.9$, $49.2$ and $49.5$\,ms, respectively. Readability improves region retention beyond these
alternatives with a modest additional latency cost.

\noindent\textbf{External medical saliency.}
BiomedCLIP supplies an external saliency map aligned to the original patch grid. We compare
selection by this saliency alone with its product with the original VLM's readability, using
CLASP normalization. Both variants retain the original CLIP features and final answering VLM;
BiomedCLIP does not replace the answering model's encoder. Guided CLASP improves coverage from
$24.40\%$ to $25.92\%$ at $10\%$ and from $11.31\%$ to $12.94\%$ at $5\%$. Open/closed scores
increase from $42.41/59.15$ to $42.95/61.13$, while TTFT including BiomedCLIP increases from
$76.3$ to $79.8$\,ms. Readability therefore also improves selection when saliency comes from a
medical encoder.

\noindent\textbf{Background analysis and qualitative selection.}
At a $10\%$ budget, random selection spends $50.3\%$ of its tokens on background,
MedPruner places $44.4\%$ of its anchors there, and DivPrune, FasterVLM and CLASP spend
$31.2\%$, $28.4\%$ and $23.1\%$, respectively. At $5\%$, MedPruner places $59.9\%$ of its
anchors on background. For each modality, the qualitative image is selected by the
CLASP-minus-FasterVLM retention gap closest to that modality's median. In the displayed brain
image, DivPrune retains more of the region than CLASP while spending more on background.

\end{document}